\documentclass[letterpaper]{article}
\usepackage[preprint]{aaai2027}
\usepackage{marvosym}
\usepackage{fontawesome5}
\usepackage[hyphens]{url}
\usepackage{graphicx}
\usepackage{natbib}
\usepackage{caption}
\usepackage{algorithm}
\usepackage{algorithmic}
\usepackage{amsmath}
\usepackage{amssymb}
\usepackage{multirow}
\usepackage{bm,array,tabularx}
\DeclareCaptionStyle{ruled}{labelfont=normalfont,labelsep=colon,strut=off}

\usepackage{booktabs}
\input{preprint_links}

\title{SLED-LoRA: Streaming LoRA Expert Discovery for Metadata-Free Continual Adaptation of Large Language Models}
\author{
    Shuquan Man\textsuperscript{\rm 1},
    Kai Tong\textsuperscript{\rm 1},
    Xiang Tan\textsuperscript{\rm 1},
    Kaixuan Chen\textsuperscript{\rm 2},
    Huiping Zhuang\textsuperscript{\rm 1}\corresponding
}
\affiliations{
    \textsuperscript{\rm 1}Shien-Ming Wu School of Intelligent Engineering, South China University of Technology\\
    \textsuperscript{\rm 2}State Key Laboratory of Blockchain and Data Security, Zhejiang University\\
    \PreprintLink{mailto:hpzhuang@scut.edu.cn}{\Letter\, hpzhuang@scut.edu.cn}
}
\copyrighttext{Accepted at the 41st AAAI Conference on Artificial Intelligence (AAAI 2027).}

\begin{document}

\maketitle

\begin{abstract}
Large language models deployed in changing environments must
continually adapt to data from evolving domains and semantic regions.
Multi-LoRA systems provide a modular solution by assigning different
data regions to specialized adapters.
Existing approaches typically assume predefined task
partitions, expert libraries, or supervised routing signals, which
are unavailable when continual streams lack task and class metadata.
Conventional continual-learning protocols often impose explicit task
boundaries and abrupt task switches, making them poorly suited to mixed
metadata-free streams.
To enable controlled evaluation, we introduce
Block-Transition Dirichlet Without-Replacement (BTD-WR), which
reorganizes examples from static benchmarks into phase-ordered streams
whose semantic composition evolves through gradual block transitions,
stochastic within-phase mixtures, and without-replacement sampling.
We propose SLED-LoRA, a streaming LoRA expert framework
centered on Residual-MDL Expert Discovery (R-MED).
R-MED reuses experts whose coverage regions contain incoming
representations and opens a new expert only when a residual group
satisfies the minimum-size and MDL-based opening criteria.
Each sample has one primary expert that updates expert geometry;
ambiguous boundary samples also train neighboring adapters without
updating their centers or radii.
The same geometry is reused for non-parametric routing.
Experiments show that SLED-LoRA achieves the highest metadata-free
accuracy under gradual mixed streams across three backbones and all
four Qwen3 scales, and outperforms the strongest baselines in both
class-incremental and joint settings without using class metadata.
Code is available at \mbox{%
\PreprintLink{https://github.com/ManFenn/SLED-LoRA}{%
  {\scriptsize\faGithub}\,\url{https://github.com/ManFenn/SLED-LoRA}}.}
\end{abstract}

\section{Introduction}

Parameter-efficient fine-tuning (PEFT) has become a standard paradigm
for adapting large language models (LLMs) to downstream tasks using
only a small fraction of trainable parameters~\citep{
Ding2023ParameterefficientFO}.
Among existing PEFT methods, Low-Rank Adaptation (LoRA) introduces
compact low-rank updates to frozen pre-trained weights, providing
parameter efficiency, modularity, and deployment flexibility~\citep{
hu2022lora}.
Continual adaptation exposes a model to heterogeneous data.
Updating a single LoRA adapter forces updates from all data regions to
share one low-rank update space, which can entangle distinct adaptation
signals and limit specialization.
Multi-LoRA expert systems provide a modular alternative, in which
different adapters specialize in different data regions and are
selected through an expert-routing mechanism~\citep{
liu2024moelora,hou-etal-2026-pass}.

\begin{figure}[t]
\centering
\includegraphics[width=\linewidth]{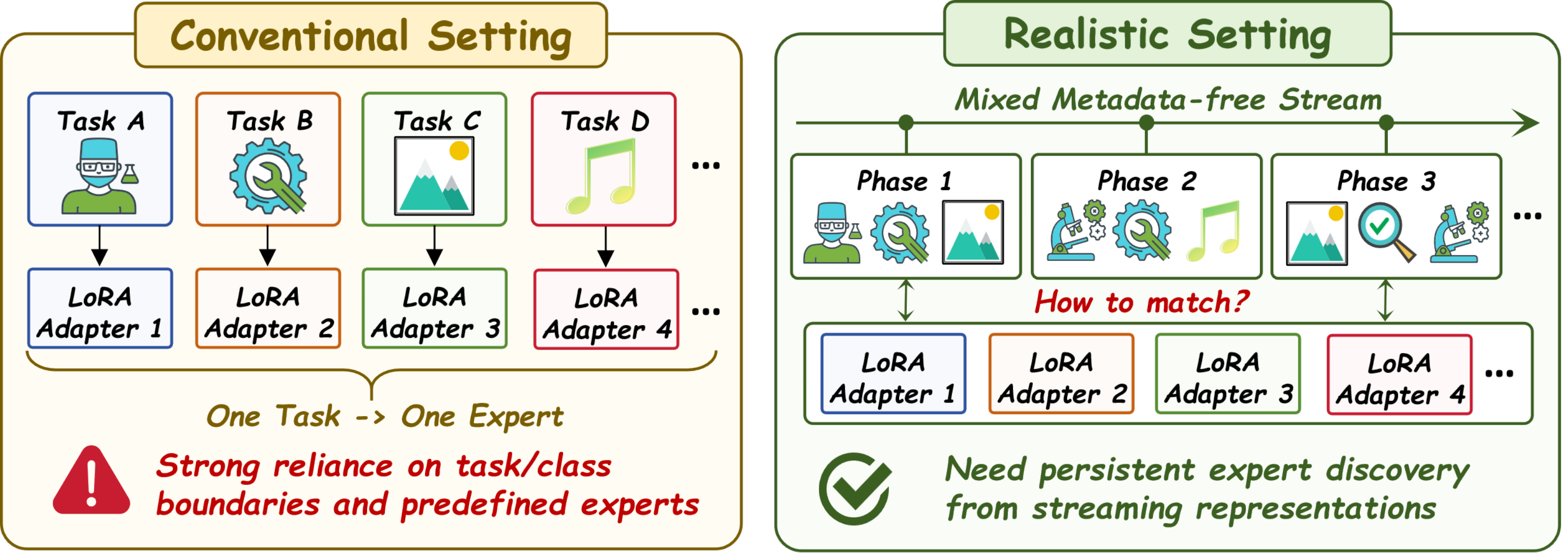}
\caption{
Conventional task-structured adaptation versus the mixed metadata-free
continual setting considered in this work.
Existing approaches rely on task-aligned boundaries and predefined
task-to-expert mappings, whereas mixed phases do not reveal which
persistent experts should be reused or newly created.
}
\label{fig:intro_gap}
\end{figure}

Existing multi-LoRA methods typically assume predefined task-specific
experts, adapter libraries, or task-structured LoRA subspaces, and
learn a router over these fixed structures~\citep{
liu2024moelora,hou-etal-2026-pass,tong2025anyssr}.
These assumptions become restrictive in metadata-free continual streams,
where task and class identities, phase-type annotations, and expert
assignments are unavailable for expert construction and routing.
Clustering-based methods construct experts from
offline instruction clusters or static data partitions, rather than
maintaining persistent experts over a phase-ordered representation
stream~\citep{gou2026mocle}.
Figure~\ref{fig:intro_gap} contrasts these conventional assumptions
with the mixed metadata-free stream setting considered in this work.

Continual expert discovery is not equivalent to conventional
clustering.
A sample assignment determines its geometric group, 
the LoRA adapter updated during training, 
and the expert selected during inference.
The problem is to preserve expert identities, assign compatible new
samples to existing experts, and create new experts only for
representations outside the current coverage regions.

To address these challenges, we introduce \textbf{BTD-WR}
(\textbf{B}lock-\textbf{T}ransition
\textbf{D}irichlet
\textbf{W}ithout-\textbf{R}eplacement),
a protocol that converts static benchmarks into controlled continual
streams with block-wise transitions, stochastic class mixtures, and
without-replacement sampling.
Under this setting, we propose \textbf{SLED-LoRA}
(\textbf{S}treaming \textbf{L}oRA
\textbf{E}xpert \textbf{D}iscovery),
a framework for constructing and maintaining LoRA experts from
streaming LLM representations.
Its core component, \textbf{R-MED}
(\textbf{R}esidual-\textbf{M}DL
\textbf{E}xpert \textbf{D}iscovery),
reuses compatible radius-bounded experts and creates new experts only
from unexplained residual structures supported by an MDL-inspired
criterion~\citep{rissanen1978modeling}.
R-MED separates geometric ownership from training membership, 
allowing ambiguous boundary samples to enter neighboring LoRA pools 
without modifying expert geometry.
The same geometry supports non-parametric routing.

Our main contributions are summarized as follows:

\begin{itemize}

\item We introduce \textbf{BTD-WR}, a stream construction protocol
that transforms static benchmarks into controlled continual streams
for metadata-free expert discovery, with block-wise transitions,
stochastic within-phase mixtures, and without-replacement sampling.

\item We propose \textbf{SLED-LoRA} with \textbf{R-MED}, which
maintains persistent expert geometry through existing-expert reuse and
residual-driven expansion.
It additionally permits training-only boundary overlap while
preserving a unique geometric assignment for each sample, and reuses
the resulting geometry for LoRA construction and routing.

\item We evaluate SLED-LoRA across three LLM backbones under gradual
mixed streams, with additional class-incremental and joint-training
evaluations.
We analyze representation choice, 
emergent expert granularity, and boundary copying.

\end{itemize}

\section{Related Work}

\subsection{Multi-LoRA Expert Adaptation}

Recent studies extend LoRA from a single adapter to modular
multi-adapter systems.
Some methods compose or fuse independently trained adapters for
cross-task transfer~\citep{
huang2024lorahub,
wang2024instance,
wu2024mixture,
shao2026icmfusion},
whereas MoE-style approaches learn routers that select, mix, or
allocate LoRA experts across tasks, tokens, or layers~\citep{
dou2024loramoe,
liu2024moelora,
hou-etal-2026-pass,
tian2024hydralora,
gao2025mola,
huang2026hotmoe,
zhuang2026ldmole}.
These methods improve specialization under heterogeneous data, but
generally assume an existing adapter inventory, static multi-task
training data, or predefined task structure.

More closely related to our setting, MoCLE conditions expert
activation on instruction clusters constructed offline, while AnySSR
uses feature-based analytic routing over task-specific LoRA
subspaces~\citep{gou2026mocle,tong2025anyssr}.
In contrast, SLED-LoRA does not assume a fixed expert library.
It continually discovers and maintains experts from the incoming
stream and reuses the resulting geometry for both LoRA pool
construction and inference-time routing.

\subsection{Continual Streams and Expert Discovery}

Continual-learning benchmarks for LLMs commonly organize predefined
datasets or tasks into a fixed sequence.
TRACE standardizes eight datasets spanning domain-specific tasks,
multilingual understanding, code generation, and mathematical
reasoning, while CITB constructs the InstrDialog and InstrDialog++
task streams for continual instruction tuning~\citep{
wang2023trace,
zhang2023citb}.
Such benchmarks are primarily designed to evaluate forgetting and
transfer under task-wise progression.
BTD-WR studies a complementary setting by converting static
benchmarks into controlled streams with block-wise transitions,
stochastic within-phase mixtures, and without-replacement sampling.
Under BTD-WR, a phase may contain multiple metadata classes and does
not define a unique expert target.

Streaming clustering provides tools for organizing unlabeled data
under distribution drift.
Classical methods maintain compact summaries or micro-clusters, such
as BIRCH and CluStream, while DenStream models density-based evolving
structures~\citep{
zhang1996birch,
aggarwal2003clustream,
cao2006denstream}.
Projected and subspace methods further address high-dimensional
streams~\citep{aggarwal2005hpstream,ntoutsi2012hddstream}.
These methods optimize evolving cluster structure rather than
persistent LoRA training pools and routing identities.
Merging, pruning, decay, or reassignment may invalidate previously
constructed expert pools and routing identities.
R-MED instead preserves established experts, expands the library only
from unexplained residual evidence, and separates unique geometric
ownership from training-only boundary copies.

\section{Metadata-free Stream Setting}

\subsection{Problem Formulation}

Continual LoRA adaptation couples parameter optimization with the 
organization of incoming samples into reusable experts. 
Conventional protocols often expose task or class identities 
through their phase structure. We preserve chronological order and
phase boundaries but withhold the metadata used to build and route experts.

Formally, let the original static benchmark be
\[
\mathcal D=\{(u_i,y_i,c_i)\}_{i=1}^{N},
\]
where \(u_i\) is an input, \(y_i\) is its benchmark target, and
\(c_i\in\mathcal C\) denotes metadata such as a subject, domain, or
task identity. We organize the benchmark into a phase-ordered stream
\[
\mathcal S=\{\mathcal D_1,\mathcal D_2,\ldots,\mathcal D_T\}.
\]

The learner observes \((u_i,y_i)\), phase order, and phase boundaries,
but not \(c_i\), block identities, phase types, mixture weights, or
expert labels.
We use \emph{metadata-free} to mean that task, class, and
expert-assignment metadata are unavailable; phase order and boundaries
remain observable.

Unlike conventional class-incremental streams, each phase may contain
multiple metadata-defined source distributions:
\[
P_t(u,y)
=
\sum_{c\in\mathcal C}\pi_{t,c}P_c(u,y),
\qquad
\sum_{c\in\mathcal C}\pi_{t,c}=1,
\]
where \(P_c\) is the distribution associated with metadata class \(c\)
and \(\pi_{t,c}\) is its phase-dependent mixture weight.
The learner observes samples from \(P_t\), but neither their metadata
identities nor the underlying mixture coefficients.

Rather than reconstructing the benchmark metadata partition, the
learner maintains an expandable expert set
\[
\mathcal E_t=\{e_1,e_2,\ldots,e_{K_t}\}.
\]

Existing expert identities persist, and new experts may be added as the
stream evolves.

\subsection{BTD-WR Stream Protocol}

We introduce \textbf{BTD-WR}
(\textbf{B}lock-\textbf{T}ransition
\textbf{D}irichlet
\textbf{W}ithout-\textbf{R}eplacement)
to construct controlled continual streams from static benchmarks.
BTD-WR reproducibly permutes the metadata classes and partitions them
into consecutive blocks.
Stable phases draw from one block, whereas transition phases mix two
adjacent blocks.
For normalized transition progress \(u\in[0,1]\), the relative block
weights are interpolated using
\[
\rho(u)=3u^2-2u^3.
\]

Within phase \(t\), the proportions of active classes are sampled as
\[
\boldsymbol{\pi}_t
\sim
\operatorname{Dirichlet}(\boldsymbol{\alpha}_t),
\]
where \(\boldsymbol{\alpha}_t\) incorporates the current block weights
and remaining sample capacities.
This samples stochastic within-phase mixtures around the prescribed
block-level transition weights.
Samples are consumed without replacement, so each benchmark example
appears at most once in the stream.

\begin{table}[t]
\centering
\small
\setlength{\tabcolsep}{3pt}
\renewcommand{\arraystretch}{1.06}
\begin{tabular}{@{}cccc@{}}
\toprule
Protocol & Block size & Transitions & Stream type \\
\midrule
\(B_{\mathrm{all}}T_0\)
& \(|\mathcal C|\)
& 0
& Joint training \\

\(B_1T_0\)
& 1
& 0
& Class-incremental \\

\(B_3T_2\)
& 3
& 2
& Gradual mixed \\
\bottomrule
\end{tabular}
\caption{Representative BTD-WR protocol configurations.}
\label{tab:btdwr}
\end{table}

A protocol is denoted by \(B_xT_y\), where \(x\) is the block size and
\(y\) is the number of transition phases between adjacent blocks.
Table~\ref{tab:btdwr} lists the evaluated configurations.

\(B_1T_0\) and \(B_{\mathrm{all}}T_0\) recover the
class-incremental and joint-training endpoints, respectively.
In \(B_3T_2\), a phase can mix several classes and need not identify a
unique expert target.
Appendix~\ref{app:btdwr} gives the label inventory, split, and phase
construction details.

\section{Method}
\label{sec:method}

\begin{figure*}[t]
\centering
\includegraphics[width=0.96\textwidth]
{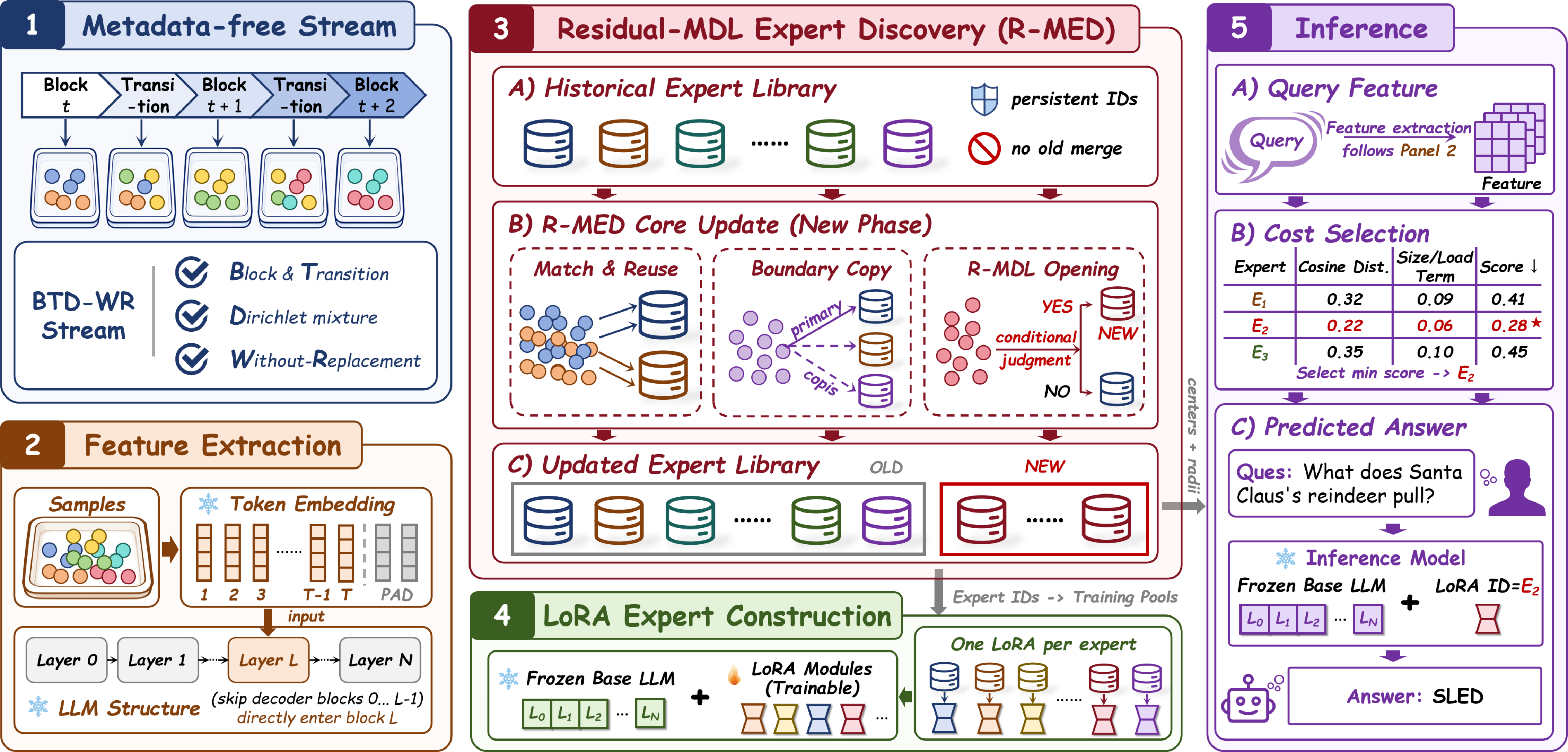}
\caption{
Overview of SLED-LoRA.
BTD-WR first constructs a phase-ordered metadata-free stream, from which a
frozen LLM extracts normalized representations.
R-MED then matches samples to persistent experts, copies ambiguous
boundary samples into neighboring training pools, and opens new experts
from unexplained residual structure.
The resulting expert identities define one LoRA training pool per
expert.
At inference time, the same feature extraction and expert geometry are
reused for non-parametric, cost-aware routing.
}
\label{fig:framework}
\end{figure*}

\subsection{Overview}

Figure~\ref{fig:framework} presents the complete SLED-LoRA pipeline.
Given a BTD-WR stream, a frozen LLM extracts a normalized representation
for each incoming sample.
R-MED maintains an append-only library, reusing compatible experts
and opening new ones only when the residual evidence supports them.

R-MED distinguishes geometric ownership from LoRA training membership.
Each sample has one primary expert, while ambiguous boundary samples may
also enter neighboring training pools without updating their centers or
radii.
These memberships define the phase-wise training pools of persistent
LoRA adapters.
During inference, SLED-LoRA reuses the maintained expert geometry and
selects a single adapter using a radius-aware cost that combines
representation distance with expert size and load.

\subsection{R-MED: Residual-MDL Expert Discovery}
\label{sec:rmed}

Before phase \(t\), the append-only expert library is
\[
\mathcal E_{t-1}
=
\{e_j\}_{j=1}^{K_{t-1}},
\]
where each expert \(e_j\) is represented by a normalized center
\(\mu_j\), an adaptive coverage radius \(R_j\), and its historical
primary size.
For an input \(u_i\), the frozen LLM representation is normalized as
\[
x_i
=
\frac{h(u_i)}{\|h(u_i)\|_2},
\qquad
d(x_i,\mu_j)
=
1-x_i^\top\mu_j,
\]
where \(d(\cdot,\cdot)\) is cosine distance.
Only non-forced primary assignments update centers and radii;
training copies and low-confidence assignments leave them unchanged.

\paragraph{Existing-Expert Reuse.}

R-MED first finds experts whose coverage contains the incoming
representation \(x\):
\[
\mathcal A_t(x)
=
\{j:d(x,\mu_j)\le R_j\}.
\]

When several experts are eligible, R-MED selects the primary expert
using
\[
\begin{gathered}
a_t(x) = \arg\min_{j\in\mathcal A_t(x)} s_t(x,j),\\
s_t(x,j) = d(x,\mu_j)
+\lambda_{\mathrm{size}}r_{\mathrm{ref}}
\log\frac{n_j^p+\ell_{t,j}+1}{\bar n_{t-1}^p+1},
\end{gathered}
\]
where \(n_j^p\) is the historical primary size,
\(\ell_{t,j}\) is the current-phase load,
\(\bar n_{t-1}^p\) is the mean historical primary size across the
current expert library, and \(r_{\mathrm{ref}}\) is a reference radius
scale.
The distance term preserves geometric compatibility, while the size
term prevents large or rapidly growing experts from dominating
overlapping regions.
Representations not covered by any expert are retained for residual
discovery rather than immediately forced to the nearest center.

\paragraph{Residual-MDL Expert Expansion.}

\begin{table*}[t]
\centering
\small
\setlength{\tabcolsep}{3.2pt}
\renewcommand{\arraystretch}{1.10}
\begin{tabular}{@{}ccccccc@{}}
\toprule
\multirow{2}{*}{Category}
& \multirow{2}{*}{Method}
& \multirow{2}{*}{Pub.}
& \multicolumn{3}{c}{Backbone}
& \multirow{2}{*}{Avg.} \\
\cmidrule(lr){4-6}
& & & Qwen3-4B & Phi-4-mini & Llama-3.2-3B & \\
\midrule

\multirow{2}{*}{Reference}
& Base
& --
& 55.82
& 43.39
& 33.90
& 44.37 \\

& TrueLabel
& Oracle Ref.
& 62.33 $\pm$ 0.27
& 48.11 $\pm$ 0.78
& 44.73 $\pm$ 0.21
& 51.72 \\

\midrule

\multirow{4}{*}{\shortstack{Multi-LoRA\\Methods}}
& AnySSR
& ICCV'25
& \underline{61.66} $\pm$ 0.90
& \underline{47.73} $\pm$ 0.15
& \underline{44.19} $\pm$ 0.17
& 51.19 \\

& MoA
& LREC-COLING'24
& 61.54 $\pm$ 0.58
& 47.39 $\pm$ 0.07
& 43.34 $\pm$ 0.50
& 50.76 \\

& HMoRA
& ICLR'25
& 60.83 $\pm$ 0.30
& 46.56 $\pm$ 0.95
& 40.16 $\pm$ 2.16
& 49.18 \\

\cmidrule(lr){2-7}
& \textbf{SLED-LoRA}
& This work
& \textbf{62.98} $\pm$ 0.27
& \textbf{50.37} $\pm$ 0.38
& \textbf{44.44} $\pm$ 0.66
& \textbf{52.60} \\
\bottomrule
\end{tabular}
\caption{
Main results under the gradual mixed \(B_3T_2\) protocol.
Results are mean $\pm$ population standard deviation over three runs.
\textbf{Bold} and \underline{underlined} values denote the best and second-best methods
without access to ground-truth metadata, respectively.
}
\label{tab:main_results}
\end{table*}

Let
\[
X_t=\{x_i:u_i\in\mathcal D_t\}
\]
denote the normalized representations observed in phase \(t\).
The unexplained representations form the residual set
\[
\mathcal R_t
=
\{x\in X_t:\mathcal A_t(x)=\varnothing\}.
\]

R-MED partitions only this residual set into candidate groups, without
reclustering historical samples or revising established expert
identities.
For a candidate \(C\), its normalized center and cosine distortion are
\[
\mu_C
=
\frac{\sum_{x\in C}x}
{\left\|\sum_{x\in C}x\right\|_2},
\qquad
\mathcal L(C)
=
\sum_{x\in C}(1-x^\top\mu_C).
\]

The gain from opening a new expert is measured by
\[
\Delta_{\mathrm{open}}(C)
=
\sum_{x\in C}
\min_{j\le K_{t-1}}d(x,\mu_j)
-
\mathcal L(C).
\]

A candidate is accepted when
\[
|C|\ge m_{\mathrm{new}},
\qquad
\Delta_{\mathrm{open}}(C)>\Omega_t,
\]
where \(\Omega_t\) is an MDL-inspired complexity
penalty~\citep{rissanen1978modeling} that increases with both the
amount of observed data and the size of the expert library.
Accepted candidates are appended as new expert identities.
Rejected residual samples are retained as low-confidence training
samples for existing experts but do not update their geometry.
Newly discovered candidates may remain non-deployable until sufficient
primary evidence has accumulated.

\paragraph{Boundary Copy.}

Conventional clustering treats a primary assignment as the complete
membership of a sample.
R-MED instead permits a boundary representation to participate in
multiple LoRA training pools while preserving one geometric owner.
Let \(a_t(x)\) denote the primary expert and
\(\mathcal B_t(x)\) the set of copied memberships.
The complete training membership is
\[
\mathcal M_t(x)
=
\{a_t(x)\}
\cup
\mathcal B_t(x).
\]

For a sample assigned to an existing primary expert, a neighboring
expert \(j\) is eligible for copying when
\[
d(x,\mu_j) \le \min\{d(x,\mu_{a_t(x)}), R_j\} + m_t^{\mathrm{copy}},
\]
where \(m_t^{\mathrm{copy}}\) controls the width of the boundary
region.
Copied samples contribute only to LoRA training and do not update the
expert center, radius, or primary count.
Setting \(\mathcal B_t(x)=\varnothing\) recovers exclusive clustering.

\subsection{LoRA Expert Construction and Routing}
\label{sec:expert_routing}

R-MED converts primary and copied memberships into the phase-\(t\)
training pool of expert \(j\):
\[
\mathcal P_{t,j}
=
\{(u_i,y_i):a_t(x_i)=j\}
\cup
\{(u_i,y_i):j\in\mathcal B_t(x_i)\}.
\]

Each deployable expert is associated with an independent LoRA adapter.
The adapter persists across phases and is updated chronologically
whenever its expert receives new samples, without replaying data from
previous phases.

At inference time, SLED-LoRA uses no learned gating network.
Evaluation after phase \(t\) uses both the expert geometry and the
adapter states saved after that phase.
The router applies the same radius-based eligibility and size-aware
assignment used during expert discovery, falls back to the nearest
deployable expert when necessary, and activates only the selected
adapter.
Thus, experts, geometry updates, and adapter updates introduced after
phase \(t\) cannot affect predictions at that phase:
\[
\hat y
=
f_{\theta_0+\Delta W_{r_t(x)}^{(t)}}(u).
\]

Boundary copying is therefore restricted to training, whereas inference
uses hard top-1 routing.
Appendix~\ref{app:rmed} specifies the full R-MED phase update.

\section{Experiments}

\subsection{Experimental Setup}

\paragraph{Benchmarks and protocols.}
We construct BTD-WR streams from
MMLU-Pro~\citep{wang2024mmlupro} and
CMMLU~\citep{li2024cmmlu}.
Their subject metadata are consolidated into 19 unified labels used
only for stream construction and post-hoc analysis, and remain hidden
from expert discovery and routing.
The main experiments use \(B_3T_2\), with \(B_1T_0\) and
\(B_{19}T_0\) serving as the class-incremental and all-class joint
settings.
Within each protocol, all methods use the same stream.

\paragraph{Compared methods and evaluation.}
We evaluate Llama-3.2-3B~\citep{meta2024llama32},
Qwen3-4B~\citep{yang2025qwen3}, and
Phi-4-mini~\citep{abouelenin2025phi4mini}.
We compare SLED-LoRA with the frozen backbone (\textbf{Base}),
\textbf{AnySSR}~\citep{tong2025anyssr},
\textbf{MoA}~\citep{feng2024mixture}, and
\textbf{HMoRA}~\citep{liao2025hmora}.
\textbf{TrueLabel}, which uses benchmark metadata for expert
construction and routing, is included as a label-informed reference.
AnySSR follows its native continual formulation.
MoA and HMoRA are adapted to phase-wise continual updates using their
method-specific routing mechanisms: MoA uses phase/domain routing,
whereas HMoRA retains its learned hierarchical router with
future-expert masking.
Neither method accesses subject or class metadata under \(B_3T_2\).
For each run, we evaluate the final trained model on the full held-out
test split and report the fraction of questions answered correctly.
This is not an average of accuracies computed at intermediate
training phases.
Trained methods are reported as mean \(\pm\) population standard
deviation over three runs; Base is evaluated once.
Appendix~\ref{app:configuration} details the experimental protocol.

\subsection{Overall Performance and Generality}
\label{sec:overall_results}

\paragraph{Gradual mixed streams.}
Table~\ref{tab:main_results} reports the main comparison under
\(B_3T_2\).
SLED-LoRA ranks first among methods without access to ground-truth
stream metadata on all three backbones and improves the average
accuracy over the strongest baseline, AnySSR, by \(1.40\) percentage
points.
SLED-LoRA also surpasses TrueLabel on Qwen3-4B and Phi-4-mini.
Benchmark metadata give a useful partition, but need not define the
best granularity for LoRA specialization.

\paragraph{Class-incremental and joint settings.}
To test whether the gains depend on the gradual mixed structure of
\(B_3T_2\), we further evaluate Qwen3-4B under the class-incremental
\(B_1T_0\) and all-class joint \(B_{19}T_0\) protocols.
Under \(B_1T_0\), phase identity coincides with the arriving class.
Under \(B_{19}T_0\), class-specific baselines construct experts from
the 19-way metadata partition, whereas HMoRA jointly trains its learned
expert set.
SLED-LoRA uses neither phase identity nor metadata labels as
expert-assignment supervision.

\begin{table}[t]
\centering
\small
\setlength{\tabcolsep}{1.8pt}
\renewcommand{\arraystretch}{1.08}
\begin{tabular}{@{}lcccc@{}}
\toprule
\multirow{2}{*}{Method}
& \multicolumn{2}{c}{\(B_1T_0\)}
& \multicolumn{2}{c}{\(B_{19}T_0\)} \\
\cmidrule(lr){2-3}
\cmidrule(lr){4-5}
& Acc. & \(\Delta_{\mathrm{Base}}\)
& Acc. & \(\Delta_{\mathrm{Base}}\) \\
\midrule
Base
& 55.82
& +0.00
& 55.82
& +0.00 \\

\midrule
AnySSR
& \underline{62.05} $\pm$ 0.27
& \underline{+6.23}
& 62.49 $\pm$ 0.24
& +6.67 \\

MoA
& 61.68 $\pm$ 0.04
& +5.85
& \underline{62.88} $\pm$ 0.46
& \underline{+7.06} \\

HMoRA
& 57.32 $\pm$ 2.03
& +1.50
& 62.12 $\pm$ 0.35
& +6.30 \\

\textbf{SLED-LoRA}
& \textbf{62.91} $\pm$ 0.28
& \textbf{+7.09}
& \textbf{65.63} $\pm$ 0.49
& \textbf{+9.80} \\
\bottomrule
\end{tabular}
\caption{
Qwen3-4B results under the class-incremental \(B_1T_0\) and
all-class joint \(B_{19}T_0\) protocols.
\textbf{Bold} and \underline{underlined} values denote the best and second-best methods, respectively.
}
\label{tab:endpoint_results}
\end{table}

As shown in Table~\ref{tab:endpoint_results}, SLED-LoRA achieves the
highest accuracy in both settings, outperforming the strongest
baselines by \(0.86\) and \(2.75\) percentage points under \(B_1T_0\)
and \(B_{19}T_0\), respectively.
Under \(B_{19}T_0\), where class-specific baselines construct experts
from the 19-way metadata partition, this gain suggests that the
representation-based partition discovered by SLED-LoRA can provide
a more suitable granularity for LoRA specialization than the
benchmark taxonomy.

\paragraph{A different stream realization.}
We repeat the Qwen3-4B comparison with stream-generation seed 43
and average three training runs. Under \(B_3T_2\), SLED-LoRA achieves
63.01\% accuracy with six experts, compared with 62.20\% for AnySSR.
Under \(B_1T_0\), it achieves 62.71\% with six experts, compared with
62.05\% for AnySSR. Mean forgetting is 3.05 and 3.16 percentage points
for SLED-LoRA under \(B_3T_2\) and \(B_1T_0\), respectively.
SLED-LoRA thus retains its accuracy advantage under another stream
realization, although updating existing adapters can still lead to
forgetting.

\begin{table}[t]
\centering
\small
\setlength{\tabcolsep}{1.7pt}
\renewcommand{\arraystretch}{1.08}
\begin{tabular}{@{}lcccc@{}}
\toprule
\multirow{2}{*}{Method}
& \multicolumn{4}{c}{Qwen3} \\
\cmidrule(lr){2-5}
& 0.6B & 1.7B & 4B & 8B \\
\midrule
Base
& 26.62
& 41.64
& 55.82
& 61.77 \\
TrueLabel
& 39.99{\scriptsize$\pm$0.37}
& 51.22{\scriptsize$\pm$0.22}
& 62.33{\scriptsize$\pm$0.27}
& 68.41{\scriptsize$\pm$0.13} \\
\midrule
AnySSR
& \underline{38.99}{\scriptsize$\pm$0.11}
& \underline{50.93}{\scriptsize$\pm$0.45}
& \underline{61.66}{\scriptsize$\pm$0.90}
& \underline{68.09}{\scriptsize$\pm$0.57} \\
MoA
& 38.46{\scriptsize$\pm$0.67}
& 50.35{\scriptsize$\pm$0.70}
& 61.54{\scriptsize$\pm$0.58}
& 67.36{\scriptsize$\pm$0.22} \\
HMoRA
& 33.39{\scriptsize$\pm$0.82}
& 49.75{\scriptsize$\pm$0.68}
& 60.83{\scriptsize$\pm$0.30}
& 64.21{\scriptsize$\pm$0.94} \\
\midrule
\textbf{SLED-LoRA}
& \textbf{40.20}{\scriptsize$\pm$0.61}
& \textbf{51.75}{\scriptsize$\pm$0.21}
& \textbf{62.98}{\scriptsize$\pm$0.27}
& \textbf{69.19}{\scriptsize$\pm$0.49} \\
\bottomrule
\end{tabular}
\caption{
Scaling results across the Qwen3 model family under \(B_3T_2\).
\textbf{Bold} and \underline{underlined} values denote the best and
second-best metadata-free methods, respectively.
}
\label{tab:qwen_scaling}
\end{table}

\paragraph{Scaling across model sizes.}
We evaluate the methods across the Qwen3 family, ranging from
0.6B to 8B parameters.
As shown in Table~\ref{tab:qwen_scaling}, SLED-LoRA achieves the
highest accuracy at all four model scales, outperforming the strongest
metadata-free baseline by \(0.82\)--\(1.32\) percentage points.
SLED-LoRA also exceeds the TrueLabel reference at all four model scales.

\subsection{Representation Geometry Analysis}
\label{sec:representation_analysis}

\begin{figure*}[t]
\centering

\begin{minipage}[t]{0.32\textwidth}
\centering
\includegraphics[width=\linewidth]
{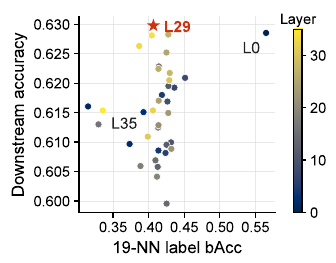}

{\footnotesize\textbf{(a) Qwen3-4B}}
\end{minipage}
\hfill
\begin{minipage}[t]{0.32\textwidth}
\centering
\includegraphics[width=\linewidth]
{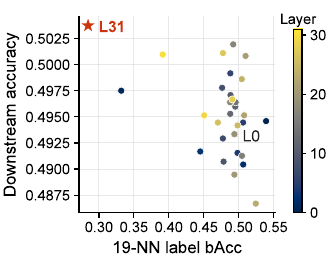}

{\footnotesize\textbf{(b) Phi-4-mini}}
\end{minipage}
\hfill
\begin{minipage}[t]{0.32\textwidth}
\centering
\includegraphics[width=\linewidth]
{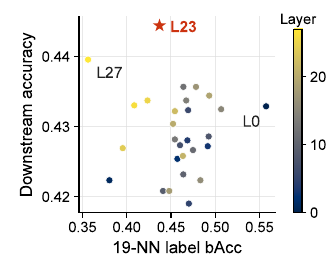}

{\footnotesize\textbf{(c) Llama-3.2-3B}}
\end{minipage}

\caption{
Relationship between metadata-label recoverability and downstream
SLED-LoRA accuracy across bypass block indices.
The horizontal axis shows 19-NN label-vote balanced accuracy, the
vertical axis shows downstream accuracy, and color indicates the bypass
block index.
Stars mark the selected bypass positions.
}
\label{fig:representation_geometry}
\end{figure*}

R-MED discovers experts from frozen LLM representations.
For each backbone, we vary the bypass block at fixed R-MED and LoRA
settings and compare downstream accuracy with post-hoc label recoverability.

\paragraph{Metadata recoverability does not track expert quality.}
Figure~\ref{fig:representation_geometry} shows no monotonic relationship
between metadata-label recoverability and downstream accuracy.
Early bypass positions often yield higher 19-NN recoverability, while
the final bypass position yields substantially lower values.
Downstream accuracy is generally highest at middle-to-late bypass
positions.
Higher metadata-label recoverability does not reliably predict
downstream expert performance.

\subsection{R-MED Robustness and Ablation}
\label{sec:rmed_robustness}

\paragraph{Why dedicated expert discovery?}
We compare R-MED with existing routing partitions and phase-causal
streaming clustering on the same Qwen3-4B L29 representations under
\(B_3T_2\).
NMI measures the correspondence between primary assignments and
metadata labels.
To account for the training-only overlap of R-MED, we additionally
define same-label pair recall as
\[
R_{\mathrm{pair}}
=
\frac{
\#\{(i,j):i<j,\ c_i=c_j,\,
\mathcal M_i\cap\mathcal M_j\neq\varnothing\}
}{
\#\{(i,j):i<j,\ c_i=c_j\}
},
\]
where \(c_i\) is the post-hoc metadata label and
\(\mathcal M_i\) is the expert-membership set of sample \(i\).
Because overlapping memberships can increase pair recall, we interpret
it jointly with NMI and downstream accuracy.

The streaming baselines include spherical
\(k\)-means~\citep{dhillon2001concept}, sequential Euclidean
\(k\)-means~\citep{macqueen1967some}, an online diagonal-covariance GMM
following recursive EM~\citep{cappe2009online}, and
BIRCH~\citep{zhang1996birch}.
All methods process phases causally.
The \(k\)-means and GMM variants use \(K=19\). We tune BIRCH on
training-only validation; R-MED uses no class-count prior.

\begin{table}[t]
\centering
\small
\setlength{\tabcolsep}{4.0pt}
\renewcommand{\arraystretch}{1.06}
\begin{tabular}{@{}lccc@{}}
\toprule
Method
& NMI
& Pair recall
& Acc. (\%) \\
\midrule
TrueLabel
& 1.000
& 1.000
& 62.33 $\pm$ 0.27 \\

\midrule
AnySSR
& 0.535
& 0.405
& 61.66 $\pm$ 0.90 \\

MoA
& \textbf{0.659}
& 0.360
& 61.54 $\pm$ 0.58 \\

Online Sph. \(k\)-means
& 0.436
& 0.745
& 59.91 $\pm$ 0.80 \\

Online Euc. \(k\)-means
& 0.440
& 0.792
& 60.57 $\pm$ 0.50 \\

Online diag. GMM
& 0.428
& 0.779
& 61.02 $\pm$ 0.71 \\

BIRCH
& 0.298
& 0.740
& 59.84 $\pm$ 0.16 \\

\midrule
\textbf{R-MED}
& 0.415
& \textbf{0.944}
& \textbf{62.98} $\pm$ 0.27 \\
\bottomrule
\end{tabular}
\caption{
Expert-discovery comparison on Qwen3-4B L29 under \(B_3T_2\).
NMI uses primary assignments, while pair recall uses all memberships.
TrueLabel is label-informed; \textbf{bold} denotes the best metadata-free result.
}
\label{tab:expert_discovery_comparison}
\end{table}

Table~\ref{tab:expert_discovery_comparison} shows that stronger
metadata recovery alone does not yield better LoRA adaptation.
Most metadata-free alternatives obtain higher NMI than R-MED,
whereas R-MED achieves the highest metadata-free pair recall and
downstream accuracy.
This contrast indicates that reconstructing the benchmark metadata
partition is not an appropriate surrogate objective for persistent
LoRA expert construction.

\begin{table}[t]
\centering
\small
\setlength{\tabcolsep}{4.2pt}
\renewcommand{\arraystretch}{1.06}
\begin{tabular}{@{}lccc@{}}
\toprule
Method
& Expert partition
& \(K\)
& Acc. (\%) \\
\midrule
TrueLabel
& Metadata labels
& 19
& 62.33 $\pm$ 0.27 \\

AnySSR
& Stream phases
& 19
& 61.66 $\pm$ 0.90 \\

\midrule
SLED-LoRA
& R-MED
& 19
& 62.55 $\pm$ 0.65 \\

\textbf{SLED-LoRA}
& R-MED
& 5
& \textbf{62.98} $\pm$ 0.27 \\
\bottomrule
\end{tabular}
\caption{
Expert-count control on Qwen3-4B L29 under \(B_3T_2\).
The label and phase partitions both contain 19 groups.
}
\label{tab:expert_count_control}
\end{table}

\paragraph{Controlling for expert count.}
To rule out gains from using fewer experts, we configure R-MED to
produce \(K=19\) deployable experts, matching the metadata-label and
phase counts under \(B_3T_2\), while keeping the representation and
LoRA settings unchanged.
As shown in Table~\ref{tab:expert_count_control}, SLED-LoRA retains 
a higher mean accuracy than AnySSR and
the label-informed TrueLabel reference at \(K=19\).
The unconstrained \(K=5\) setting performs better, so matching the
label or phase count is not always optimal.

\paragraph{R-MED component ablation.}
On Qwen3-4B under \(B_3T_2\), full R-MED reaches 62.98\% with five
experts. Removing size-aware assignment lowers accuracy to 62.56\%,
and removing MDL regularization lowers it to 61.61\%, both at the
same expert count. These comparisons show that the assignment and
opening rules matter even when the final count is unchanged.
Using a fixed radius instead yields 61.19\% with two experts,
illustrating how coverage affects the granularity of discovery.
In joint training, removing size-aware assignment drops accuracy
from 65.63\% to 63.23\% and reduces \(K\) from 4 to 3.

\begin{table}[t]
\centering
\small
\setlength{\tabcolsep}{2.2pt}
\renewcommand{\arraystretch}{1.08}
\begin{tabular}{@{}lcccc@{}}
\toprule
\multirow{2}{*}{Model}
& Positive/
& No copy
& Copy
& Gain \\
& Active
& (\%)
& (\%)
& (pp) \\
\midrule
Qwen3-4B
& 10/14
& 61.26
& 61.63
& +0.37 \\

Phi-4-mini
& 10/12
& 49.06
& 49.42
& +0.36 \\

Llama-3.2-3B
& 8/14
& 42.60
& 43.04
& +0.44 \\

\midrule
\textbf{Overall}
& \textbf{28/40}
& \textbf{51.07}
& \textbf{51.46}
& \textbf{+0.39} \\
\bottomrule
\end{tabular}
\caption{
Aggregated boundary-copy ablation across bypass block indices.
No-op configurations are excluded.
}
\label{tab:copy_summary}
\end{table}

\begin{figure}[!t]
\centering
\includegraphics[width=0.97\linewidth]
{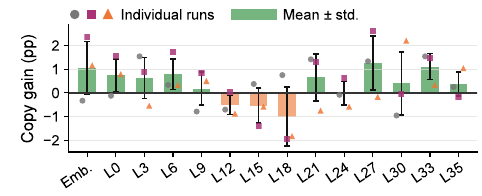}

{\footnotesize\textbf{(a) Qwen3-4B}}

\smallskip
\includegraphics[width=0.97\linewidth]
{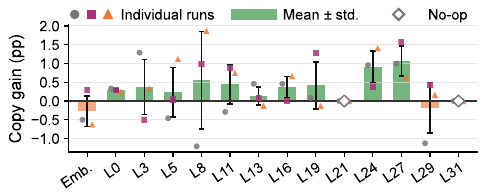}

{\footnotesize\textbf{(b) Phi-4-mini}}

\smallskip
\includegraphics[width=0.97\linewidth]
{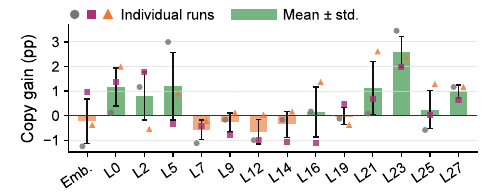}

{\footnotesize\textbf{(c) Llama-3.2-3B}}

\caption{
Accuracy gains from boundary copying across bypass block indices.
Bars show means and error bars show population standard deviations.
Colored markers show individual runs; hollow diamonds mark no-ops at zero.
}
\label{fig:copy_gain}
\end{figure}
\paragraph{Boundary-copy ablation.}
We rerun R-MED with boundary copying disabled while keeping the
other R-MED and LoRA settings unchanged. Copies do not directly update
the neighboring expert's center, radius, or primary count, but they
can influence future expert discovery through evidence counts.
This comparison measures the overall effect of copying, rather than
holding the discovery trajectory fixed. The purpose of copying is to
let neighboring adapters learn the same ambiguous examples, so either
expert is better prepared if selected at inference.

As shown in Table~\ref{tab:copy_summary}, 
boundary copying improves the aggregate accuracy 
across the three backbones by \(0.39\) percentage points. 
Figure~\ref{fig:copy_gain} shows that the effect varies 
with bypass block index: gains are more pronounced in 
shallow and middle-to-late layers, 
whereas several intermediate layers exhibit neutral or negative changes.

\paragraph{Matched sample exposure.}
To assess whether the main comparison is explained by extra training
records, we increase AnySSR's adapter-training sample exposure by
approximately 25.7\% to match SLED-LoRA under \(B_3T_2\) on Qwen3-4B.
At matched exposure, AnySSR improves from 61.66\% to 61.81\%,
versus 62.98\% for SLED-LoRA.

\section{Conclusion}

We introduced BTD-WR to construct controlled continual streams
for metadata-free expert discovery and SLED-LoRA to 
discover and maintain LoRA experts from streaming LLM representations. 
Its core component, R-MED, preserves compatible experts, 
expands the library from unexplained residual structure, 
and separates geometric ownership from LoRA training membership. 
The resulting geometry defines adapter-specific training pools 
and supports non-parametric routing. Across three backbones, 
SLED-LoRA consistently outperforms metadata-free baselines under 
gradual mixed streams and remains effective in class-incremental 
and joint settings, often surpassing label-informed references. 
The results show that persistent LoRA experts can be discovered and 
routed directly from streaming representations without 
predefined task or class structures.

\bibliography{aaai2027}

\clearpage
\appendix
\raggedbottom
\setcounter{secnumdepth}{2}
\setcounter{figure}{0}
\setcounter{table}{0}
\renewcommand{\thefigure}{S\arabic{figure}}
\renewcommand{\thetable}{S\arabic{table}}
\renewcommand{\thealgorithm}{S\arabic{algorithm}}
\numberwithin{equation}{section}
\setcounter{topnumber}{3}
\twocolumn[{\section*{Technical Appendices}\medskip}]
\suppressfloats[t]
\section{BTD-WR Data Construction and Label Unification}
\label{app:btdwr}

\subsection{Dataset processing}
We use MMLU-Pro and CMMLU. Both sources are converted to a common multiple-choice representation and split with the same class-stratified 80/10/10 training/validation/test policy. MMLU-Pro contributes 14 category labels that remain separate. The 67 CMMLU subjects are collapsed into five CMMLU-only superclasses: China-specific, humanities/other, medical/agriculture/food, social-science/law/business, and STEM. Source qualification is retained throughout; similarly named labels from the two datasets are never merged across sources.

Table~\ref{tab:dataset-summary} reports the resulting source-level dataset statistics, Table~\ref{tab:validation-split} records the role of each split, Table~\ref{tab:protocol-config} defines the three temporal protocols, and Table~\ref{tab:unified-labels} lists the unified paper-facing labels.

\begin{table}[t]
\centering
\caption{Dataset statistics under the class-stratified 80/10/10 split.}
\label{tab:dataset-summary}
\small
\setlength{\tabcolsep}{3.6pt}
\begin{tabular}{lrrrrr}
\toprule
Source & Original & Unified & Train & Val. & Test \\
\midrule
CMMLU & 67 & 5 & 9,531 & 1,191 & 1,195 \\
MMLU-Pro & 14 & 14 & 9,620 & 1,203 & 1,209 \\
Combined & 81 & 19 & 19,151 & 2,394 & 2,404 \\
\bottomrule
\end{tabular}
\end{table}

\begin{table}[t]
\centering
\caption{Class-stratified split used by the reported $B_3T_2$ experiments.}
\label{tab:validation-split}
\small
\setlength{\tabcolsep}{5pt}
\begin{tabular}{lrrl}
\toprule
Split & Rows & Target & Role \\
\midrule
Training & 19,151 & 80\% & Model fitting \\
Validation & 2,394 & 10\% & Configuration development \\
Test & 2,404 & 10\% & Final evaluation \\
\bottomrule
\end{tabular}
\end{table}

\begin{table}[t]
\centering
\caption{Materialized BTD-WR protocol settings.}
\label{tab:protocol-config}
\small
\setlength{\tabcolsep}{5pt}
\begin{tabular}{ll}
\toprule
Item & Configuration \\
\midrule
Sources & MMLU-Pro + CMMLU \\
Split & Class-stratified 80/10/10 \\
Main stream & $B_3T_2$, stream seed 0 \\
Class-incremental stream & $B_1T_0$, stream seed 42 \\
Joint stream & $B_{19}T_0$, one phase \\
Block size & 3 (remainder allowed) \\
Stable phases per block & 1 \\
Transition phases per edge & 2 \\
Transition locations & $u\in\{1/3,2/3\}$ \\
$\alpha_0/\alpha_1$ & $0.3/10.0$ \\
Capacity temperature & $\tau=0.5$ \\
Sampling & Without replacement \\
Within-phase order & Shuffled \\
\bottomrule
\end{tabular}
\end{table}

\paragraph{Independent validation split.}
Within each source-qualified class, a deterministic shuffle assigns distinct samples to the training, validation, and test subsets. Validation is used for configuration selection, and test is held out for final evaluation. For $B_3T_2$, the same unified-label order, block partition, and phase schedule are materialized independently in all three subsets using stream seed 0.

\subsection{BTD-WR allocation}
BTD-WR first permutes the 19 unified labels and partitions the order into consecutive blocks. A stable phase samples up to three active labels from its block without replacement, weighted by their pool sizes. In a transition phase, three active-label slots are divided between the adjacent blocks according to their block weights (with capacity-aware rounding), after which labels are sampled within each block in the same way. Adjacent blocks are connected by two transition phases with normalized progress $u\in\{1/3,2/3\}$ and smoothstep weight
\begin{equation}
\rho(u)=3u^2-2u^3.
\end{equation}
For an active label $c$ in phase $t$, the Dirichlet concentration is
\begin{equation}
\alpha_{t,c}=0.3+10\,w_{t,b(c)}r_{t,c}^{0.5},
\end{equation}
where $w_{t,b(c)}$ is the current block weight and $r_{t,c}$ is the remaining-capacity ratio.
The within-phase mixture is sampled as
\begin{equation}
\bm{\pi}_t\sim\operatorname{Dirichlet}\!\left((\alpha_{t,c})_{c\in\mathcal A_t}\right),
\end{equation}
where $\mathcal A_t$ is the planned active-label set. The materialized streams use all available examples. If $t$ is the last planned active phase of label $c$, all of its remaining examples are forced into phase $t$. For every other active label, let $h_{t,c}$ denote its number of remaining active phases (including $t$) and $M_{t,c}$ its remaining capacity. The optional phase target is
\begin{equation}
q_t=\sum_{c\in\mathcal A_t:\,t<t_c^{\rm last}}\left\lceil\frac{M_{t,c}}{h_{t,c}}\right\rceil.
\end{equation}
These $q_t$ optional records are allocated according to $\bm{\pi}_t$, clipped by remaining capacity, and floored. Residual units are allocated first by fractional remainder and then round-robin over labels with available samples. Samples are popped from label-specific queues without replacement and shuffled within each realized phase.

\begin{figure}[H]
\centering
\includegraphics[width=\textwidth]{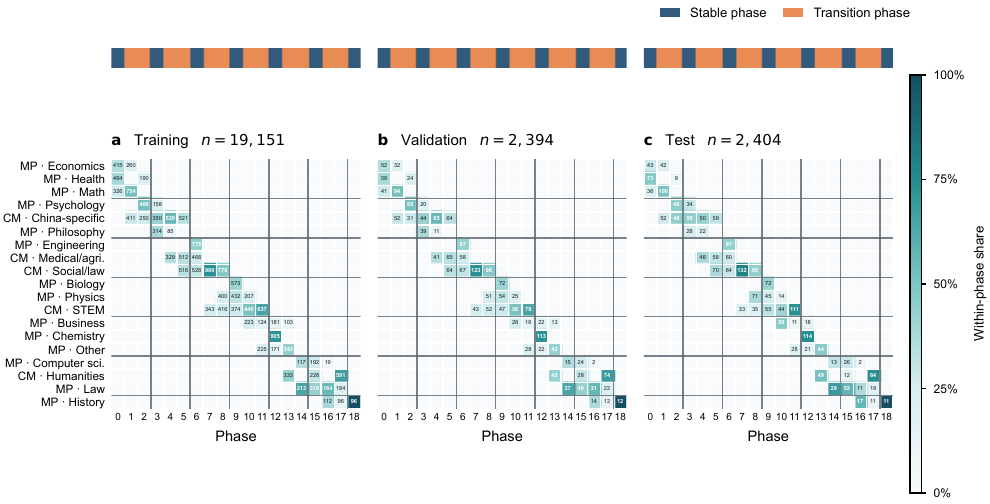}
\caption{Realized training, validation, and test compositions of $B_3T_2$ (stream seed 0). Cells report exact sample counts and color encodes within-phase proportion. Rows follow the sampled label order; horizontal and vertical rules delimit successive three-label blocks. The top strips distinguish stable phases from transitions. CM and MP denote CMMLU and MMLU-Pro.}
\label{fig:btdwr-counts}
\end{figure}

Table~\ref{tab:b3t2-blocks} records the sampled block order, while Figure~\ref{fig:btdwr-counts} visualizes the corresponding phase-wise composition of the materialized $B_3T_2$ stream.

The auxiliary $B_1T_0$ stream uses the same 19 unified labels and places one label in each of 19 stable phases; it is materialized with stream seed 42. The $B_{19}T_0$ endpoint places all 19 labels in one joint phase. Thus the three protocols isolate blended temporal drift, class-incremental arrival, and joint training while preserving the same label inventory.

\onecolumn

\noindent
\begin{minipage}[t]{0.57\textwidth}
\vspace{0pt}
\centering
\captionof{table}{The 19 source-qualified labels used to construct the streams.}
\label{tab:unified-labels}
\small
\setlength{\tabcolsep}{2.5pt}
\renewcommand{\arraystretch}{1.02}
\begin{tabularx}{\linewidth}{@{}rl>{\raggedright\arraybackslash}Xrrrr@{}}
\toprule
ID & Source & Unified label & \shortstack{Original\\subjects} & Train & Val. & Test \\
\midrule
0 & CMMLU & china specific & 14 & 2,052 & 256 & 257 \\
1 & CMMLU & humanities other & 9 & 1,152 & 144 & 145 \\
2 & CMMLU & medical agri food & 8 & 1,309 & 164 & 164 \\
3 & CMMLU & social science law business & 19 & 2,802 & 350 & 351 \\
4 & CMMLU & stem & 17 & 2,216 & 277 & 278 \\
5 & MMLU-Pro & biology & 1 & 573 & 72 & 72 \\
6 & MMLU-Pro & business & 1 & 631 & 79 & 79 \\
7 & MMLU-Pro & chemistry & 1 & 905 & 113 & 114 \\
8 & MMLU-Pro & computer science & 1 & 328 & 41 & 41 \\
9 & MMLU-Pro & economics & 1 & 675 & 84 & 85 \\
10 & MMLU-Pro & engineering & 1 & 775 & 97 & 97 \\
11 & MMLU-Pro & health & 1 & 654 & 82 & 82 \\
12 & MMLU-Pro & history & 1 & 304 & 38 & 39 \\
13 & MMLU-Pro & law & 1 & 880 & 110 & 111 \\
14 & MMLU-Pro & math & 1 & 1,080 & 135 & 136 \\
15 & MMLU-Pro & other & 1 & 739 & 92 & 93 \\
16 & MMLU-Pro & philosophy & 1 & 399 & 50 & 50 \\
17 & MMLU-Pro & physics & 1 & 1,039 & 130 & 130 \\
18 & MMLU-Pro & psychology & 1 & 638 & 80 & 80 \\
\bottomrule
\end{tabularx}

\end{minipage}\hfill%
\begin{minipage}[t]{0.40\textwidth}
\vspace{0pt}
\centering
\captionof{table}{Exact block assignment for the materialized $B_3T_2$ stream (stream seed 0).}
\label{tab:b3t2-blocks}
\small
\setlength{\tabcolsep}{4pt}
\begin{tabularx}{\linewidth}{@{}c>{\raggedright\arraybackslash}X@{}}
\toprule
Block & Unified labels \\
\midrule
0 & MMLU-Pro: economics; MMLU-Pro: health; MMLU-Pro: math \\ 
1 & MMLU-Pro: psychology; CMMLU: china specific; MMLU-Pro: philosophy \\ 
2 & MMLU-Pro: engineering; CMMLU: medical agri food; CMMLU: social science law business \\ 
3 & MMLU-Pro: biology; MMLU-Pro: physics; CMMLU: stem \\ 
4 & MMLU-Pro: business; MMLU-Pro: chemistry; MMLU-Pro: other \\ 
5 & MMLU-Pro: computer science; CMMLU: humanities other; MMLU-Pro: law \\ 
6 & MMLU-Pro: history \\ 
\bottomrule
\end{tabularx}

\end{minipage}

\twocolumn
\section{R-MED Implementation}
\label{app:rmed}

Throughout this section, bold italic lowercase symbols denote vectors, calligraphic uppercase symbols denote sets, and ordinary italic symbols denote scalar quantities.

\subsection{Expert state and adaptive radius}
Each expert $e_j$ stores an L2-normalized center $\bm{\mu}_j$, an accumulated primary-feature vector, a primary count, an auxiliary training-membership count, a deployability flag, and online moments of distances from non-forced primary assignments. The auxiliary count covers both boundary copies and forced train-only memberships; it is not used as the historical primary size. For a new geometry-updating primary representation $\bm{x}$, the accumulated vector is incremented and renormalized to update $\bm{\mu}_j$. Let $\bar d_j$ and $s_j$ be the running mean and sample standard deviation of primary-assignment distances measured against the pre-update center. The expert radius is
\begin{equation}
R_j=\operatorname{clip}(\bar d_j+\gamma s_j,R_{\min},R_{\max}).
\end{equation}
When no distance observation is available, $R_{\mathrm{cold}}$ is used. The reference scale $r_{\mathrm{ref}}$ is the clipped median radius of the current expert library. Forced assignments and boundary copies never update centers or radius moments.

\subsection{Assignment to existing experts}
For an L2-normalized representation $\bm{x}$, cosine distance and the eligible expert set are
\begin{equation}
d(\bm{x},\bm{\mu}_j)=1-\bm{x}^\top\bm{\mu}_j,\qquad
\mathcal A_t(\bm{x})=\{j:d(\bm{x},\bm{\mu}_j)\le R_j\}.
\end{equation}
If $\mathcal A_t(\bm{x})$ is nonempty, the primary expert is
\begin{equation}
\begin{gathered}
a_t(\bm{x})=\arg\min_{j\in\mathcal A_t(\bm{x})}s_t(\bm{x},j),\\
s_t(\bm{x},j)=d(\bm{x},\bm{\mu}_j)+\lambda_{\mathrm{size}}r_{\mathrm{ref}}
\log\frac{n_j^p+\ell_{t,j}+1}{\bar n_{t-1}^{p}+1},
\end{gathered}
\end{equation}
where $n_j^p$ is the historical primary count, $\ell_{t,j}$ is the load assigned to $j$ in the current phase, and $\bar n_{t-1}^{p}=K_{t-1}^{-1}\sum_j\max(n_j^p,1)$. Samples outside every current radius enter the residual set instead of being immediately absorbed by the nearest expert.

\subsection{Residual splitting and expert opening}
Let $\mathcal R_t=\{\bm{x}:\mathcal A_t(\bm{x})=\varnothing\}$. R-MED recursively bisects $\mathcal R_t$ with deterministic spherical two-means~\cite{dhillon2001concept}. The first center is the first candidate row; the second is the row least similar to it. Each split performs at most eight iterations. For candidate $C$,
\begin{equation}
\bm{\mu}_C=\frac{\sum_{\bm{x}\in C}\bm{x}}{\|\sum_{\bm{x}\in C}\bm{x}\|_2},\qquad
\mathcal L(C)=\sum_{\bm{x}\in C}(1-\bm{x}^\top\bm{\mu}_C).
\end{equation}
A proposed split $C\rightarrow(C_1,C_2)$ has gain
\begin{equation}
\Delta_{\mathrm{split}}=\mathcal L(C)-\mathcal L(C_1)-\mathcal L(C_2).
\end{equation}
Let $u_j$ be the number of distinct record identities associated with expert $j$ before phase $t$, including train-only memberships. The implementation uses the evidence counter
\begin{equation}
N_t^\star=|\mathcal X_t|+\sum_{j\in\mathcal E_{t-1}}\max(n_j^p,u_j)
\end{equation}
and evaluates the MDL-inspired complexity penalty~\citep{rissanen1978modeling} at an active-library size $k$ as
\begin{equation}
\Omega_t(k)=\beta\max(r_{\mathrm{ref}},10^{-4})\log(N_t^\star+1)\log(k+2).
\end{equation}
Both children must contain at least $m_{\mathrm{new}}$ samples, and the split gain must exceed $\Omega_t(K_{t-1})$ (the reported split-penalty multiplier is 1). When old experts exist and $q$ candidates have already been accepted in the current phase, the next terminal candidate is opened if
\begin{align}
|C|&\ge m_{\mathrm{new}},\\
\Delta_{\mathrm{open}}(C)&>\Omega_t(K_{t-1}+q),\\
\Delta_{\mathrm{open}}(C)&=\sum_{\bm{x}\in C}\min_{j\in\mathcal E_{t-1}}d(\bm{x},\bm{\mu}_j)-\mathcal L(C).
\end{align}
When the library is empty, every terminal residual group satisfying $|C|\ge m_{\mathrm{new}}$ is accepted. The largest residual group is used only as a fallback if no terminal group satisfies the minimum-evidence condition. This cold-start branch is important: the implementation does not arbitrarily retain only the largest valid group. After at least one expert exists, rejected residual rows are force-assigned to the nearest expert as low-confidence, train-only records and do not alter geometry. Expert IDs are append-only and are never merged, deleted, or relabeled.

\subsection{Boundary copy and deployment}
For an existing-expert primary assignment, the implementation traverses the distance-ranked list after its nearest entry and skips the selected primary expert. With
\begin{equation}
m_t^{\mathrm{copy}}=\max(0.15r_{\mathrm{ref}},0.01),
\end{equation}
a row is copied to secondary expert $j$ when
\begin{align}
d(\bm{x},\bm{\mu}_j)-d(\bm{x},\bm{\mu}_{a_t(\bm{x})})&\le m_t^{\mathrm{copy}},\\
d(\bm{x},\bm{\mu}_j)&\le R_j+m_t^{\mathrm{copy}}.
\end{align}
The reported settings impose no explicit copy cap, so one row may enter several secondary training pools. Copies have zero geometry weight. The implementation supports micro experts through a deployment threshold; in the reported settings $m_{\mathrm{deploy}}=m_{\mathrm{new}}$, so every accepted candidate is immediately deployable.

Algorithm~\ref{alg:rmed} summarizes the complete phase update, including assignment, residual discovery, expert opening, forced assignment, and state updates.

\begin{algorithm*}[t]
\caption{R-MED phase update}
\label{alg:rmed}
\begin{algorithmic}[1]
\REQUIRE Phase-representation set $\mathcal X_t$ and expert state $\mathcal E_{t-1}$
\ENSURE Updated state $\mathcal E_t$, primary assignments, and copy memberships
\STATE Compute active radii and $r_{\mathrm{ref}}$; initialize residual set $\mathcal R_t\leftarrow\varnothing$
\FOR{each $\bm{x}\in\mathcal X_t$ in stream order}
  \STATE Compute $\mathcal A_t(\bm{x})$
  \IF{$\mathcal A_t(\bm{x})\neq\varnothing$}
    \STATE Select the primary expert by the size-regularized score and add eligible training-only copies
  \ELSE
    \STATE Add $\bm{x}$ to $\mathcal R_t$
  \ENDIF
\ENDFOR
\STATE Recursively split $\mathcal R_t$ with deterministic spherical two-means
\IF{$\mathcal E_{t-1}=\varnothing$}
  \STATE Accept every terminal candidate with at least $m_{\mathrm{new}}$ rows
  \IF{none is accepted} \STATE initialize one expert from the largest residual group \ENDIF
\ELSE
  \STATE Open each terminal candidate satisfying the minimum-size and MDL-opening tests
\ENDIF
\STATE Force-assign rejected residual rows to the nearest available expert as train-only records
\STATE Update centers, radius moments, primary counts, and deployment states from non-forced primary rows; record auxiliary train-only memberships separately
\RETURN $\mathcal E_t$ and assignments
\end{algorithmic}
\end{algorithm*}

\subsection{Routing and evaluation time}
At evaluation, the router repeats radius eligibility and size-regularized assignment without creating experts or updating geometry. If no deployable expert covers a query, it falls back to the nearest deployable expert. Prediction activates only the primary adapter; copy memberships remain training-only.

The backbone-specific R-MED parameters used by this implementation are collected in Table~\ref{tab:rmed-profiles}.

\begin{table}[H]
\centering
\caption{Backbone-specific R-MED parameter settings.}
\label{tab:rmed-profiles}
\setlength{\tabcolsep}{4pt}
\begin{tabular}{lcc}
\toprule
Backbone & $\gamma/\lambda_{\rm size}$ & $m_{\rm new}/m_{\rm deploy}$ \\
\midrule
Qwen3-4B & 1.25 / 0.75 & 150 / 150 \\
Phi-4-mini & 2.00 / 0.25 & 300 / 300 \\
Llama-3.2-3B & 0.75 / 1.00 & 200 / 200 \\
\bottomrule
\end{tabular}
\par\smallskip
\begin{minipage}{\linewidth}
\small\raggedright
Common values are $\beta=0.25$, $R_{\rm cold}=0.25$, $R_{\min}=0.02$, $R_{\max}=0.8$, copy margin $\max(0.15r_{\rm ref},0.01)$, copy center weight 0, no explicit copy cap, and at most 8 spherical two-means iterations.
\end{minipage}
\end{table}

\newpage
\section{Experimental Protocol}
\label{app:configuration}

Table~\ref{tab:selected-configurations} lists the feature-extraction layers, and Table~\ref{tab:feature-config} specifies the representation extraction. For each backbone, the R-MED profile was selected on validation data and held fixed across the embedding and all bypass positions.

\begin{table}[H]
\centering
\caption{SLED-LoRA bypass layers by backbone and stream protocol.}
\label{tab:selected-configurations}
\setlength{\tabcolsep}{4pt}
\begin{tabular}{lll}
\toprule
Protocol & Backbone & Representation \\
\midrule
$B_3T_2$ & Qwen3-4B & Bypass L29 \\
$B_3T_2$ & Phi-4-mini & Bypass L31 \\
$B_3T_2$ & Llama-3.2-3B & Bypass L23 \\
$B_1T_0$ & Qwen3-4B & Bypass L27 \\
$B_{19}T_0$ & Qwen3-4B & Bypass L27 \\
$B_3T_2$ & Qwen3-0.6B & Bypass L19 \\
$B_3T_2$ & Qwen3-1.7B & Bypass L22 \\
$B_3T_2$ & Qwen3-8B & Bypass L23 \\
\bottomrule
\end{tabular}
\end{table}

Each expert adapter is updated in ascending phase order. Adapter parameters persist between phases, while the optimizer and scheduler are recreated for each phase. A phase update uses only rows assigned in that phase, including confident primary rows, copied rows, and forced train-only rows; no cumulative replay pool is used.

The training target is the correct option letter followed by EOS, with prompt-token labels masked. At evaluation, the first token of each valid option letter is scored from the final prompt-token logits. We normalize over valid choices and select the most probable option.

\twocolumn[{%
    \begin{minipage}{\textwidth}
    \noindent
    \begin{minipage}[t]{\dimexpr(\textwidth-\columnsep)/2\relax}
    \vspace{0pt}
    \centering
\captionof{table}{Bypass-feature extraction configuration.}
\label{tab:feature-config}
\small
\setlength{\tabcolsep}{4pt}
\begin{tabularx}{\columnwidth}{@{}l>{\raggedright\arraybackslash}X@{}}
\toprule
Feature setting & Value \\
\midrule
Backbone state & Frozen \\
Input & Multiple-choice prompt \\
Maximum length & 2048 \\
Compute / stored precision & bfloat16 / float16 \\
Token aggregation & Mean pooling \\
Pre-clustering processing & L2 normalization \\
Bypass L$\ell$ & Feed embeddings directly to block $\ell$; pool its output \\
\bottomrule
\end{tabularx}

    \end{minipage}\hfill%
    \begin{minipage}[t]{\dimexpr(\textwidth-\columnsep)/2\relax}
    \vspace{0pt}
    \subsection{Baseline adaptations}
    Table~\ref{tab:baseline-protocols} specifies the baselines' supervision and routing signals. TrueLabel is a label-informed oracle reference. AnySSR retains its analytic router, MoA uses phase/domain routing, and HMoRA retains its learned hierarchical router with future-expert masking during continual updates. Under $B_1T_0$, phase identity coincides with the arriving class. Under joint $B_{19}T_0$, class-specific baselines use 19 class adapters, whereas HMoRA jointly trains 19 learned experts. In the joint setting, MoA uses the same hard metadata-class partition and routing as TrueLabel. SLED-LoRA receives no metadata-label assignment target in any protocol.
    \end{minipage}\par\medskip
    \centering
\captionof{table}{Exact protocol adaptations used for the retained baseline comparisons.}
\label{tab:baseline-protocols}
\small
\setlength{\tabcolsep}{5pt}
\renewcommand{\arraystretch}{1.05}
\begin{tabular}{lp{0.25\textwidth}p{0.27\textwidth}p{0.27\textwidth}}
\toprule
Method & $B_3T_2$ & $B_1T_0$ & $B_{19}T_0$ \\
\midrule
Base & \multicolumn{3}{l}{Frozen backbone without an adapter.} \\
TrueLabel & One adapter per metadata class with oracle class routing. & One class per phase; oracle class routing. & Nineteen class adapters with oracle routing. \\
AnySSR & Phase adapter bank with an analytic RLS router, updated in phase order. & Incremental phase adapters; phase identity coincides with the current class. & Nineteen class adapters with a learned class router. \\
MoA & Phase/domain routing over the retained phase-adapter bank. & Incremental phase/domain routing. & Hard metadata-class routing over the same 19 class-adapter bank. \\
HMoRA & Nineteen hierarchical experts, future experts masked, top-1 routing, phase-ordered updates. & Incremental top-1 hierarchical routing. & Nineteen experts trained jointly with top-2 routing. \\
SLED-LoRA & \multicolumn{3}{p{0.79\textwidth}}{R-MED constructs the persistent expert library without metadata-label assignment targets; adapters are trained in phase order from the discovered primary, copy, and forced memberships.} \\
\bottomrule
\end{tabular}

    \end{minipage}\par\medskip
}]

\section{Diagnostic Metrics}
\label{app:metrics}

For primary cluster IDs $C$ and metadata labels $Y$, normalized mutual
information is
\begin{equation}
\operatorname{NMI}(C,Y)=\frac{I(C;Y)}{[H(C)+H(Y)]/2}.
\end{equation}
We learn the cluster-to-label mapping from training assignments by
Hungarian matching~\citep{kuhn1955hungarian} and freeze it for test.
An unmatched cluster takes its training-set majority label.

\newpage
Balanced accuracy averages recall across the 19 labels:
\begin{equation}
\operatorname{bAcc}=\frac{1}{19}\sum_{c=1}^{19}\frac{\operatorname{TP}_c}{N_c}.
\end{equation}
For mapped balanced accuracy, predictions use the frozen mapping above.
For 19-NN label-vote balanced accuracy, each example is classified
by a vote over its 19 nearest other representations in the same split
(leave-one-out). These diagnostics do not supply metadata to R-MED or
its inference router.

Same-label pair recall uses all training memberships, including copies.
A pair is recovered when its two samples share a metadata label and at
least one expert membership, as defined in the main text.

\end{document}